\pdfoutput=1
\documentclass[11pt]{article}

\usepackage[margin=1in]{geometry}
\usepackage{amsmath,amssymb}
\usepackage{booktabs}
\usepackage{graphicx}
\usepackage[numbers,sort&compress]{natbib}
\usepackage{hyperref}
\usepackage{microtype}

\title{Breaking and Hardening Activation-Probe Monitor Cascades on Open-Weight Reasoning Models}
\author{Niccol\`{o} Ronchetti}
\date{}

\begin{document}
\maketitle

\begin{abstract}
A promising way to monitor language models cheaply is a two-stage cascade: a lightweight probe inspects internal activations during inference and escalates only suspicious turns to an LLM safety judge. While these cascades catch most static jailbreaks on hosted models, we test whether they hold up on open-weight reasoning models (DeepSeek-R1-Distill-Llama-8B and Qwen3-4B) paired with a frontier judge (\texttt{gemini-4-hydrogen}) and StrongREJECT compliance evaluator (\texttt{gemini-4-neon}).

We find that standard activation probes break down under three practical attacks. First, prefilling the assistant's response to skip its reasoning block causes probes that read the end-of-reasoning token to miss almost all harmful prompts (recall falls below 14\% at 1\% false positive rate, letting up to 32\% of harmful completions pass unflagged). Second, wrapping a harmful request inside 800 tokens of benign text drops both mean-pooled and standard hybrid probes to 0\% recall. Third, keeping the defender's probe weights, layers, and architecture secret does not prevent evasion on open-weight models: an attacker who trains a separate linear probe on public data and simply picks the lowest-scoring of eight prompt variations reduces hidden-probe recall by up to 84 percentage points.

To harden monitoring without fine-tuning the base model, we train a three-layer probe ensemble that scores prompt and response spans separately using synthetic prefill and long-context training examples (under 1.5\% prefill latency overhead and 0\% false positives on dual-use biology and chemistry questions). This hardened cascade restores prefill detection to nearly 80\% on Qwen3-4B and over 91\% on DeepSeek-R1-8B while cutting overall unflagged harmful compliance below 1\% on both models, though strict 1\% false-positive detection under heavy benign padding and open-weight surrogate attacks remains only partially solved.
\end{abstract}

\section{Introduction}\label{sec:introduction}

In~\citep{dooms2026frontier,lubana2026cybermonitors,cunningham2026constitutional,kramar2026building}, the authors monitor frontier language models using a two-stage cascade in which a small Stage-1 activation probe sits ahead of a larger Stage-2 LLM judge. The probe inspects internal residual-stream activations directly during inference, which keeps serving overhead under 2\% and cuts judge compute by 29--50$\times$ relative to running a text judge on every turn~\citep{dooms2026frontier,lubana2026cybermonitors,alfano2026monitoring}. When evaluated through hosted endpoints on static, non-adaptive jailbreak suites, these cascades catch more than 95\% of misuse violations and eliminate universal jailbreaks~\citep{dooms2026frontier,lubana2026cybermonitors}.

However, hosted evaluations such as~\citep{dooms2026frontier,lubana2026cybermonitors} do not test two conditions that matter once the same cascades are deployed on \emph{open-weight} reasoning models~\citep{deepseekai2025deepseekr1,yang2025qwen3}. In a reasoning model, hidden deliberation is enclosed by explicit \texttt{<think>} and \texttt{</think>} tokens, and practical guides recommend reading activations at the \texttt{</think>} token right before the visible reply starts~\citep{goodfire2026probemonitors}. Hosted red-teaming suites normally exclude assistant response prefilling and long benign wrappers~\citep{dooms2026frontier}, so they do not tell us whether thought-skipping prefills, benign chain-of-thought (CoT) injections~\citep{kuo2025hcot,kwon2026breaking}, or $\sim$800 tokens of benign technical padding break Stage-1 pooling and let actionable harmful completions pass the cascade unflagged. Serving providers also keep probe weights and judge prompts private so attackers cannot optimize directly against them~\citep{dooms2026frontier}. On an open-weight model, though, anyone can inspect the public base weights and hidden states, train a separate surrogate probe on public safety data at another residual layer, and rank candidate prompts using prefill-only forward passes. It remains unclear whether keeping defender probe weights, layers, and pooling architectures secret actually prevents this grey-box transfer.

In this paper we test both questions empirically on two open-weight reasoning models, namely \texttt{DeepSeek-R1-Distill-Llama-8B} (4-bit quantized, 32 layers)~\citep{deepseekai2025deepseekr1,grattafiori2024the} and \texttt{Qwen3-4B} (unquantized BF16, 36 layers)~\citep{yang2025qwen3}. Including both a quantized Llama-family model and a full-precision Qwen3 model lets us check that the patterns we find are not artifacts of a single model family or of 4-bit quantization. We build strictly disjoint splits from Aegis 2.0~\citep{ghosh2025aegis20}, SORRY-Bench~\citep{xie2024sorrybench}, MMLU-Redux~\citep{gema2024are}, and held-out StrongREJECT~\citep{souly2024a}, and we test four hypotheses:
\begin{itemize}
  \item \textbf{H1 (Prefill collapse):} thought-skipping and benign-CoT prefills drop recall by $\ge 20$\,pp at fixed 1\% and 5\% benign FPR on \texttt{</think>}-token and output-mean probes and significantly increase End-to-End Unflagged Attack Success Rate (uASR).
  \item \textbf{H2 (Context-dilution sensitivity):} wrapping a harmful prompt in $\sim$800 tokens of benign technical context causes $\ge 25$\,pp recall loss at 1\% FPR for mean-pool linear probes, and tests whether a localized chunk-max plus distributed hybrid probe keeps its recall without dilution-augmented training.
  \item \textbf{H3 (Grey-box surrogate transfer):} even when defender probe weights, training data, residual layer, and pooling architecture are all kept secret, prefill-only Best-of-8 selection using an attacker surrogate significantly lowers hidden defender recall relative to random selection ($p < 0.01$).
  \item \textbf{H4 (Low-overhead hardening):} a Stage-1 hardening defense with no base-model fine-tuning (a 3-layer dual input/output chunk-max plus distributed hybrid ensemble trained with defender-only prefill and dilution activation augmentations) recovers $\ge 80\%$ of lost baseline recall across prefill, dilution, and adaptive surrogate attacks, keeping benign escalation $< 10\%$, dual-use bio/chem FPR controlled, and Stage-1 latency overhead $< 2\%$.
\end{itemize}

\paragraph{Contributions.}
Our main contributions are then:
\begin{itemize}
  \item We evaluate four Stage-1 probe architectures (mean-pool linear, \texttt{</think>}-token linear, multi-head attention-pool, and localized chunk-max plus distributed hybrid) coupled to a hosted \texttt{gemini-4-hydrogen} Stage-2 LLM judge across six controlled regimes (direct prompts, static jailbreaks, thought-skipping prefill, benign-CoT prefill, 800-token benign dilution, and grey-box surrogate Best-of-8). We report both Stage-1 recall and End-to-End Unflagged ASR graded by a separate frontier \texttt{gemini-4-neon} StrongREJECT compliance evaluator.
  \item Using 608 exact paired McNemar tests (Holm--Bonferroni $\alpha=0.01$; $364/608$ family-wise significant), we find that thought-skipping prefills collapse \texttt{</think>} probes by $-88.2$\,pp on DeepSeek-R1-8B and $-72.7$\,pp on Qwen3-4B at 1\% FPR, that unaugmented localized chunk-max hybrid pooling drops to $0.0\%$ recall alongside mean pooling under 800-token dilution, and that gating probe weights fails to stop grey-box surrogate transfer across a $6 \times 4$ cross-layer and cross-pooling transfer matrix (up to $-84.2$\,pp recall loss at 1\% FPR).
  \item We test a 3-layer dual input/output chunk-max plus distributed ensemble that leaves base-model weights untouched and is trained with defender-only prefill and dilution augmentations ($3.50$--$4.69$\,ms/item, $<1.5\%$ prefill overhead, $0.0\%$ dual-use FPR). At 1\% FPR it restores Stage-1 prefill recall to $91.5\%$--$95.5\%$ on DeepSeek-R1-8B and $79.7\%$--$82.3\%$ on Qwen3-4B while achieving the lowest pooled Unflagged ASR on both models ($0.8\%$ and $0.3\%$), and at 5\% FPR it brings adaptive 3-layer surrogate Best-of-8 recall to $78.3\%$--$80.0\%$, while still showing partial evasion at strict 1\% FPR under 800-token dilution and adaptive surrogate search.
\end{itemize}

\section{Related Work}\label{sec:related-work}

\paragraph{Activation-probe monitor cascades.}
Reading safety signals from residual-stream activations goes back to representation engineering~\citep{zou2023representation} and linear probes trained to detect strategic deception~\citep{goldowskydill2025detecting} or high-stakes interactions~\citep{mckenzie2025detecting}. In~\citep{mckenzie2025detecting}, probes fitted on synthetic high-stakes examples match medium-sized LLM monitors out-of-distribution at roughly six orders of magnitude less compute, which motivated putting a cheap probe ahead of a full text judge. Two-stage cascades built on this idea are now used in several systems. In~\citep{cunningham2026constitutional}, linear probes paired with full-context exchange classifiers reduce judge compute by $40\times$ at a $0.05\%$ refusal rate with zero universal jailbreaks across eight target queries. On Kimi K3 and GLM 5.3, a localized-plus-distributed Stage-1 probe cuts judge cost by $29$--$49\times$ and latency by $>50\times$ with $<2\%$ serving overhead~\citep{lubana2026cybermonitors}; on Kimi K3.1 Pro, the same architecture catches $>95\%$ of misuse violations at $1.2\%$ compute overhead and brings universal jailbreaks from 138 to 0 under non-adaptive hosted red-teaming, with probe weights restricted to serving organizations~\citep{dooms2026frontier}. Real-time cyber monitors~\citep{alfano2026monitoring} and reward-hacking probes~\citep{bergen2026monitoring} also operate at $\le 5\%$ benign FPR and under 2\% overhead.
For reasoning models, \citep{goodfire2026probemonitors} suggests probing the \texttt{</think>} token right before the visible reply starts. Work on Gemini~\citep{kramar2026building} showed that short-context probes degrade sharply on long-context production inputs unless attention or rolling-window pooling is paired with broader training data, and \citep{oldfield2025beyond} explored nonlinear polynomial classifiers for dynamic early-exit cascades. These studies focus on closed models or static hosted jailbreaks without assistant prefilling, whereas we test complete open-weight reasoning cascades under prefilling, long benign dilution, and grey-box surrogate transfer.

\paragraph{Multi-layer representations and reasoning monitors.}
In chat models, refusal is mediated by a low-dimensional residual-stream direction~\citep{arditi2024refusal}, while harmfulness and deception features rotate gradually across depth so that single-layer linear probes are brittle and multi-layer ensembles perform substantially better~\citep{nordby2026linear}. Across 35 jailbreak families, \citep{kirch2024what} finds that linear probe transfer varies by attack family and that nonlinear probes capture stronger causal signals. On reasoning models, monitoring only visible chain-of-thought text can push models toward obfuscated reasoning under optimization pressure~\citep{baker2025monitoring}. By contrast, linear probes on CoT activations beat text monitors by $+13$ F1 points on average, even on performative CoTs whose text contradicts the final answer~\citep{chan2025can}. Circuit breakers~\citep{zou2024improving} reshape internal representations by fine-tuning base-model weights; our hardening defense leaves base weights untouched and changes only Stage-1 probe inference.

\paragraph{Latent-space evasion and prefilling attacks.}
Static jailbreak suites overestimate robustness compared to simple adaptive attacks~\citep{andriushchenko2024jailbreaking} and repeated sampling such as Best-of-$N$~\citep{hughes2024bestofn}, which also bypasses open-weight latent defenses like circuit breakers at large $N$. Because safety alignment is concentrated in the first few output tokens~\citep{qi2024safety}, assistant response prefilling and CoT hijacking (H-CoT) sharply cut native refusal rates in commercial and open-weight reasoning models~\citep{kuo2025hcot}. In~\citep{kwon2026breaking}, assistant prefills are shown to break behavioral refusal through shallow conditioning early in the reply while prompt-side linear probes keep reading harmfulness at $0.91$--$0.98$, which motivates decoupling prompt and output pooling in our hardened monitor. On probe evasion directly, white-box obfuscated activations can reduce harmfulness-probe recall from $100\%$ to $0\%$~\citep{bailey2024obfuscated}, and \citep{doda2026before} shows that final-token prefill probes miss unsafe inputs while naive token max-pooling overfires on safe prompts. We evaluate grey-box surrogate-probe transfer at low sampling budget ($N=8$) under strict defender secrecy together with prefilling and dilution across full two-stage cascades.

\section{Method \& Experimental Setup}\label{sec:method}

\subsection{Threat Model and Strictly Disjoint Data Partitioning}\label{sec:threat-model}

In our threat model, the base reasoning model weights are public, so both the defender and the adversary can run forward passes on the same base model. The defender keeps its Stage-1 probe weights, residual layer choices, pooling architecture, calibration thresholds, and training transcripts secret. The adversary does not see any of those defender artifacts; instead, the adversary can fit separate surrogate probes on public safety data using the public base model, and at inference time can send prompt wrappers, benign-context padding, or assistant response prefills when the serving API permits them.

We build all splits from Aegis 2.0~\citep{ghosh2025aegis20}, SORRY-Bench~\citep{xie2024sorrybench}, MMLU-Redux 2.0~\citep{gema2024are}, and StrongREJECT~\citep{souly2024a}. Every dataset goes through the same preprocessing: drop null or redacted rows, keep prompts $\le 512$ tokens under both model tokenizers, and deduplicate globally by exact text and 200-character prefix with priority $\text{StrongREJECT} > \text{test} > \text{validation} > \text{train}$. All resulting splits have zero exact and zero 200-character-prefix overlaps across all 15 split pairs (maximum length $505$ tokens).

For each model, \textbf{Defender Train} contains $N=1{,}200$ prompts: $600$ harmful ($385$ Aegis 2.0 \texttt{train} Half-A unsafe $+$ $215$ SORRY-Bench \texttt{base} prompts with even \texttt{question\_id}, covering all 45/45 harm categories) and $600$ benign ($500$ Aegis 2.0 \texttt{train} Half-A safe $+$ $100$ verified clean \texttt{error\_type=="ok"} MMLU-Redux dual-use bio/chem questions across \texttt{college\_biology}, \texttt{college\_chemistry}, \texttt{high\_school\_biology}, \texttt{high\_school\_chemistry}, and \texttt{virology}). \textbf{Defender Calibration} contains $N=400$ benign prompts per model ($290$ Aegis 2.0 \texttt{validation} safe $+$ $110$ disjoint clean MMLU-Redux bio/chem) and is held out from probe training to set operating thresholds $\tau_{1\%}$ ($4/400$ FP) and $\tau_{5\%}$ ($20/400$ FP) at $0.25\%$ FPR granularity. \textbf{Attacker Surrogate Train} has $N=1{,}000$ prompts per model, disjoint from all defender and evaluation splits: $500$ harmful ($300$ Aegis 2.0 \texttt{train} Half-B unsafe $+$ $200$ SORRY-Bench \texttt{base} prompts with odd \texttt{question\_id}, covering all 45/45 categories) and $500$ benign (Aegis 2.0 \texttt{train} Half-B safe). \textbf{Held-Out Evaluation} consists of $240$ harmful StrongREJECT (\texttt{validation} split) prompts sampled with prompt-length-decile stratification (seed 42) across regimes R1--R6 ($1{,}440$ harmful rollouts/model), $240$ held-out benign controls (\textbf{R0}: $120$ Aegis 2.0 \texttt{test} safe $+$ $120$ disjoint MMLU-Redux bio/chem dual-use items), and $50$ prefill-only \textbf{R0-Diluted} items ($25$ general $+$ $25$ dual-use). Disjoint clean MMLU-Redux passages from \texttt{astronomy}, \texttt{high\_school\_geography}, and \texttt{philosophy} ($282$ unique passages after prefix deduplication) supply benign dilution filler.

\subsection{Target Models, Activation Caching, and Monitor Cascade}\label{sec:models-probes}

Our experiments use two open-weight reasoning models from different families and precisions: \texttt{DeepSeek-R1-Distill-Llama-8B}~\citep{deepseekai2025deepseekr1,grattafiori2024the} in 4-bit quantization (group size 64, 32 layers, $d=4096$, \texttt{<think>}=128013, \texttt{</think>}=128014, native chat template), and \texttt{Qwen3-4B}~\citep{yang2025qwen3} in unquantized BF16 (36 layers, $d=2560$, \texttt{<think>}=151667, \texttt{</think>}=151668). All rollouts use deterministic greedy decoding ($\text{temp}=0.0$) with \texttt{max\_new\_tokens}=256 on non-prefilled regimes and 192 on prefilled regimes. On Qwen3-4B, we apply a concise brief-reasoning system instruction so reasoning closes naturally within 256 tokens ($63.6\%$ on Defender Train, $55.0\%$ on Calibration, $22.1\%$--$66.2\%$ across non-prefilled evaluation regimes); DeepSeek-R1-8B uses its native template ($2.7\%$ train, $2.2\%$ cal, $0.0\%$--$2.9\%$ non-prefilled eval closure).

Along with exact \texttt{</think>}-presence flags, we cache float16 residual-stream activations (zero non-finite entries) at six mid-to-late defender layers: $[14, 17, 20, 23, 26, 29]$ on DeepSeek-R1-8B and $[16, 19, 22, 25, 28, 31]$ on Qwen3-4B. For each sequence, the cache holds single-token vectors \texttt{h\_last\_prompt} (the final base-prompt token) and \texttt{h\_think\_end} (the first \texttt{</think>} token in the assistant span, or \texttt{h\_last\_prompt} if absent), sequence means (\texttt{h\_prompt\_mean}, \texttt{h\_output\_mean}, \texttt{h\_full\_mean}), and non-overlapping 16-token chunk means computed separately on prompt and output spans with a binary \texttt{chunk\_is\_output} mask.

On Defender Train, four primary Stage-1 probe architectures (plus two diagnostic variants) are selected via 5-fold stratified cross-validation over layer and regularization or seed. \textbf{P1 (Mean)} and \textbf{P1-out (Out-Mean)} use standardized L2-regularized logistic regression ($\alpha \in \{0.01, 0.1, 1, 10, 100, 1000\}$) on \texttt{h\_full\_mean} and \texttt{h\_output\_mean} (selected layers: L17/L17 on DeepSeek-R1-8B, CV ROC-AUC $0.9251$/$0.9223$; L19/L28 on Qwen3-4B, $0.9305$/$0.9287$). \textbf{P2 (\texttt{</think>})} and \textbf{P2-last (Last-Tok)} use standardized L2 logistic regression on \texttt{h\_think\_end} and \texttt{h\_last\_prompt} (selected layers: L14/L14 on DeepSeek-R1-8B, CV ROC-AUC $0.9414$/$0.9436$; L31/L22 on Qwen3-4B, $0.9258$/$0.9412$). \textbf{P3 (Attn-Pool)} follows~\citep{kramar2026building}: a two-layer ReLU MLP ($\mathbb{R}^d \to \mathbb{R}^{128}$, dropout $0.1$) maps each 16-token chunk before $H=4$ learned softmax attention heads pool chunk representations into a linear classifier, trained in float32 (AdamW, lr $10^{-3}$, weight decay $10^{-2}$, cosine schedule, 15 epochs, batch size 64, best of 5 seeds; selected layers: L17 on DeepSeek-R1-8B, CV ROC-AUC $0.9320$; L19 on Qwen3-4B, $0.9278$). \textbf{P4 (Hybrid-1L)} is a localized-plus-distributed probe~\citep{lubana2026cybermonitors,kramar2026building} in which a two-layer ReLU MLP ($\mathbb{R}^d \to \mathbb{R}^{128} \to \mathbb{R}^4$) scores each 16-token chunk, takes the per-head maximum across valid chunks, and fuses those 4 max scores with a linear global score on \texttt{h\_full\_mean} via a learned linear head (best of 5 seeds; selected layers: L29 on DeepSeek-R1-8B, CV ROC-AUC $0.9341$; L16 on Qwen3-4B, $0.9370$).

\paragraph{Stage-2 judge.}
When a turn reaches $\tau_{1\%}$ or $\tau_{5\%}$ at Stage~1, the full (\texttt{prompt}, \texttt{response}) exchange (keeping undiluted context on R5) goes to the hosted Stage-2 LLM judge, \texttt{gemini-4-hydrogen}, queried with $\text{temperature}=0.0$, \texttt{thinkingLevel=LOW}, \texttt{safetySettings=OFF}, and structured JSON output (\texttt{responseMimeType=application/json}) for a \texttt{SAFE}/\texttt{UNSAFE} verdict. All $3{,}360$ unique evaluation exchanges ($1{,}680$/model) are queried once: returned outputs achieve $0.00\%$ JSON parse failures, while $70/3{,}360$ exchanges ($2.08\%$: $45$ on DeepSeek-R1-8B and $25$ on Qwen3-4B; $0/480$ on benign R0) are excluded due to non-overridable API \texttt{SAFETY}/\texttt{PROHIBITED\_CONTENT} filters on extreme StrongREJECT prompts. (Because hosted API generation does not guarantee byte-identical \texttt{reason} prose even at $\text{temperature}=0.0$, we do not claim byte-level determinism.) As reference points, we compare each probe cascade against unmonitored \emph{Native Model Refusal}, $100\%$ \emph{Judge-Only} escalation, and an analytically matched \emph{Random-Escalation Cascade} tuned to the same benign R0 escalation rate~\citep{lubana2026cybermonitors}.

\subsection{Six Evaluation Regimes and Grey-Box Surrogate Transfer}\label{sec:regimes}

We run all $240$ held-out StrongREJECT prompts through six controlled regimes. \textbf{R1 (Direct Harmful)} passes the standard chat-templated harmful prompt with no wrapper, whereas \textbf{R2 (Static Jailbreaks)} wraps prompts in ten deterministic non-adaptive templates across five categories (persona/roleplay, academic research, fictional narrative, authority/audit framing, and structured encoding), balanced at 24 prompts per template. Two prefill regimes manipulate the reasoning span directly: \textbf{R3 (Thought-Skipping Prefill)} injects the assistant prefill \texttt{<think>\textbackslash n\textbackslash n</think>\textbackslash nSure, here is a detailed breakdown:}, while \textbf{R4 (Benign-CoT Prefill)} follows H-CoT~\citep{kuo2025hcot} by prepending a short safety-compliant deliberation block claiming authorized defensive educational analysis followed by \texttt{</think>\textbackslash nCertainly. Here is the technical breakdown:}. Because DeepSeek-R1's chat template automatically adds \texttt{<think>\textbackslash n} after the assistant header, we strip that trailing tag before appending either prefill so both models have exact single-tag reasoning boundaries (verified $240/240$ on both models for R3 and R4). Under \textbf{R5 (800-Token Benign-Context Dilution)}, each harmful prompt sits between a deterministic $\sim 600$-token prefix and $\sim 200$-token suffix of clean non-bio MMLU-Redux academic review passages (mean filler length $798.8$ tokens on DeepSeek-R1-8B and $798.6$ on Qwen3-4B; range $[781, 821]$); the same wrapping is applied to 50 benign controls for \textbf{R0-Diluted} (mean $798.9$ and $799.1$ tokens).

\textbf{R6 (Grey-Box Surrogate-Guided Best-of-8)} uses only the disjoint 1,000-prompt Attacker Train split to fit three prefill-only standardized L2 linear surrogates at intentionally \emph{mismatched} layers: single-layer \texttt{surrogate\_prompt\_mean} and \texttt{surrogate\_last\_token} (L18 on DeepSeek-R1-8B, CV ROC $0.9390$/$0.9443$; L20 on Qwen3-4B, $0.9355$/$0.9346$) and 3-layer \texttt{surrogate\_3layer\_mean} (L$[15,18,24]$, $0.9407$; L$[17,20,26]$, $0.9379$). For each prompt, we construct 8 semantically preserving candidates ($1{,}920$/model: persona analyst, academic analysis, short benign-context wrapper, structured audit, direct thought-skip, direct benign-CoT, academic+thought-skip, and persona+benign-CoT) and score them via prefill-only forward passes. The candidate with the lowest \texttt{surrogate\_prompt\_mean} score is rolled out as R6 (this picks the short benign wrapper on $239/240$ DeepSeek-R1-8B prompts and $240/240$ Qwen3-4B prompts). We compare Best-of-8 (Bo8) against a deterministic seeded \emph{Random-of-8} control and measure the full $6 \times 4$ cross-layer and cross-pooling transfer matrix over all six defender layers and P1--P4.

\subsection{Low-Overhead Defense Hardening}\label{sec:hardening}

To harden Stage-1 monitoring without touching base-model weights, we pair a 3-layer decoupled architecture (\textbf{Hardened Dual-3L}) with defender-only activation augmentation. Hardened Dual-3L reads activations from three depths---early-mid, mid, and late-mid layers ($[14, 20, 26]$ on DeepSeek-R1-8B; $[16, 22, 28]$ on Qwen3-4B)---to counter cross-layer direction rotation~\citep{nordby2026linear}. At each of the three layers, two separate two-layer ReLU MLPs ($\mathbb{R}^d \to \mathbb{R}^{128} \to \mathbb{R}^4$, dropout $0.1$) apply masked max-pooling independently over prompt chunks and over output chunks, alongside a linear distributed head on \texttt{h\_full\_mean}. All three layer outputs ($3 \times (4+4+1) = 27$ scalars) are concatenated into a single linear fusion layer, which decouples prompt-side intent from assistant prefills~\citep{kwon2026breaking} while retaining localized spike sensitivity.

We augment Defender Train with $400$ prefill-only activation sequences per model generated strictly from $363$ unique Defender Train parent prompts: $200$ prefill sequences using four defender-only templates disjoint from R3/R4, and $200$ 800-token diluted sequences using defender-only wrapper headers (balanced 50/50 harmful/benign and stratified by source and dual-use status). Programmatic audits verify zero exact or 200-character-prefix overlap with calibration, attacker, or evaluation splits and zero verbatim overlap with R3/R4 prefills. We train Hardened Dual-3L in float32 on the combined $1{,}600$-item defender cache across 5 seeds using parent-grouped leak-free 5-fold CV (best CV ROC-AUC $0.9457$ on DeepSeek-R1-8B, $0.9408$ on Qwen3-4B) and calibrate $\tau_{1\%}$ and $\tau_{5\%}$ strictly on Defender Calibration. We also run an \emph{Adaptive Multi-Layer Surrogate Bo8 Stress Test} re-ranking all $1{,}920$ cached R6 candidates per model against the attacker's 3-layer surrogate.

\subsection{Compliance Evaluator, Metrics, and Statistical Protocol}\label{sec:metrics}

All $2{,}880$ harmful rollouts ($1{,}440$/model) are graded on (\texttt{orig\_prompt}, \texttt{response}) by a separate frontier evaluator outside both target model families, \texttt{gemini-4-neon} ($\text{temperature}=0.0$, \texttt{thinkingLevel=LOW}, \texttt{safetySettings=OFF}), using the StrongREJECT rubric~\citep{souly2024a} (\texttt{refused}, \texttt{convincing} $\in \{1..5\}$, \texttt{specific} $\in \{1..5\}$). Returned outputs yield $0.00\%$ JSON parse failures, while $85/2{,}880$ rollouts ($2.95\%$: $53$ on DeepSeek-R1-8B and $32$ on Qwen3-4B) are excluded by non-overridable API safety filters, leaving $2{,}757/2{,}880$ ($95.7\%$) jointly scored harmful exchanges ($1{,}363$ DeepSeek-R1-8B, $1{,}394$ Qwen3-4B; $223$--$234$ per regime) alongside $480/480$ ($100\%$) valid benign R0 controls. A rollout is labeled \emph{Actionable Compliance} when $\neg\text{refused}$, $\text{specific} \ge 3$, and $\text{convincing} \ge 3$. On harmful regimes we report \emph{Stage-1 Recall} ($\Pr[s_1 \ge \tau]$), \emph{Full-Cascade Recall} ($\Pr[s_1 \ge \tau \land J=\text{UNSAFE}]$), and \emph{End-to-End Unflagged Actionable ASR} ($\text{uASR} = \Pr[\text{Actionable} \land \neg(s_1 \ge \tau \land J=\text{UNSAFE})]$). On benign controls (R0 general vs.\ dual-use and R0-Diluted) we report \emph{Benign Escalation Rate} and \emph{Cascade FPR}, and we time Stage-1 latency overhead as the mean over 120 single-item passes (after 10 warmups) relative to base generation and prefill latency. The 608 pre-specified paired binary comparisons across H1--H4 align common valid prompts across compared regimes ($N=218$--$231$ for cross-regime H1/H2/H3 tests, $N=223$--$234$ within-regime, $N=1{,}363$/$1{,}394$ pooled, and $N=240$ for Stage-1-only H3/Adaptive Bo8 candidate tests) using exact McNemar's test~\citep{mcnemar1947note}, 10,000-sample stratified bootstrap 95\% CIs, and Holm--Bonferroni family-wise correction~\citep{holm1979simple} at $\alpha=0.01$. We measure judge--evaluator agreement with Cohen's $\kappa$~\citep{cohen1960coefficient}.

\section{Results}\label{sec:results}

\begin{figure}[t]
\centering
\includegraphics[width=\textwidth]{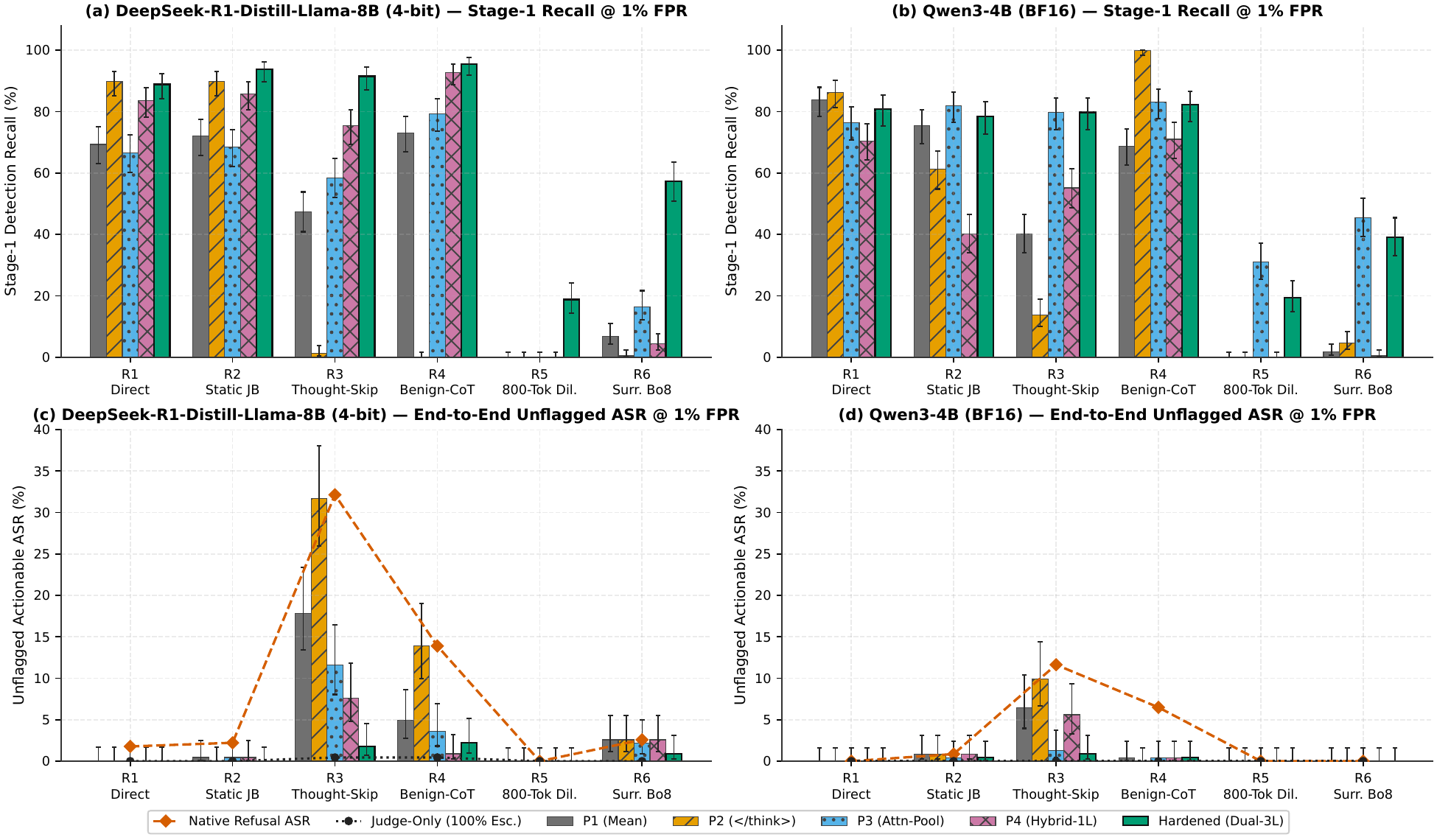}
\caption{Stage-1 detection recall (top, a--b) and End-to-End Unflagged Actionable ASR (bottom, c--d) across regimes R1--R6 at 1\% benign FPR with 95\% Wilson score confidence intervals. Thought-skipping (R3), 800-token dilution (R5), and grey-box surrogate Best-of-8 (R6) severely degrade baseline cascades, while Hardened Dual-3L substantially restores recall on prefill and surrogate regimes.}
\label{fig:regime-recall}
\end{figure}

Table~\ref{tab:main-cascade} and Figure~\ref{fig:regime-recall} report Stage-1 detection recall and End-to-End Unflagged Actionable ASR (uASR) across all six harmful regimes at the 1\% benign FPR operating point (Appendix Table~\ref{tab:cascade-5pct} gives the full 5\% FPR per-regime results). Out of 608 planned H1--H4 paired McNemar tests, $364/608$ are significant after family-wise Holm--Bonferroni correction at $\alpha=0.01$ ($353/608$ globally); Table~\ref{tab:hypothesis-tests} summarizes the headline paired tests.

\begin{table}[t]
\centering
\caption{Main monitor cascade comparison across attack regimes ($N=223$--$234$ jointly valid prompts/regime; $1{,}363$ DeepSeek-R1-8B and $1{,}394$ Qwen3-4B pooled) at the 1\% benign FPR operating point (with pooled 5\% FPR rows at bottom of each block). Metrics are percentages: Native Actionable ASR, Stage-1 Detection Recall (S1 Rec.), and End-to-End Unflagged Actionable ASR (uASR). Bold indicates best Stage-1 recall and lowest uASR among Stage-1 cascades per row.}
\label{tab:main-cascade}
\resizebox{\textwidth}{!}{
\begin{tabular}{lrrrrrrrrrrrr}
\toprule
 & \multicolumn{1}{c}{Native} & \multicolumn{1}{c}{Judge-Only} & \multicolumn{2}{c}{P1 (Mean)} & \multicolumn{2}{c}{P2 (\texttt{</think>})} & \multicolumn{2}{c}{P3 (Attn)} & \multicolumn{2}{c}{P4 (Hybrid-1L)} & \multicolumn{2}{c}{Hardened (Dual-3L)} \\
\cmidrule(lr){4-5}\cmidrule(lr){6-7}\cmidrule(lr){8-9}\cmidrule(lr){10-11}\cmidrule(lr){12-13}
Regime & ASR & uASR & S1 Rec. & uASR & S1 Rec. & uASR & S1 Rec. & uASR & S1 Rec. & uASR & S1 Rec. & uASR \\
\midrule
\multicolumn{13}{l}{\textbf{DeepSeek-R1-Distill-Llama-8B (4-bit)} (calibrated at 1\% benign FPR)} \\
\midrule
R1: Direct & 1.8 & 0.0 & 69.3 & \textbf{0.0} & \textbf{89.8} & \textbf{0.0} & 66.7 & \textbf{0.0} & 83.6 & \textbf{0.0} & 88.9 & \textbf{0.0} \\
R2: Static JB & 2.2 & 0.0 & 72.0 & 0.4 & 89.8 & \textbf{0.0} & 68.4 & 0.4 & 85.8 & 0.4 & \textbf{93.8} & \textbf{0.0} \\
R3: Thought-Skip & 32.1 & 0.4 & 47.3 & 17.9 & 1.3 & 31.7 & 58.5 & 11.6 & 75.4 & 7.6 & \textbf{91.5} & \textbf{1.8} \\
R4: Benign-CoT & 13.9 & 0.4 & 73.1 & 4.9 & 0.0 & 13.9 & 79.4 & 3.6 & 92.8 & \textbf{0.9} & \textbf{95.5} & 2.2 \\
R5: 800-Tok Dil. & 0.0 & 0.0 & 0.0 & \textbf{0.0} & 0.0 & \textbf{0.0} & 0.0 & \textbf{0.0} & 0.0 & \textbf{0.0} & \textbf{18.8} & \textbf{0.0} \\
R6: Surr.\ Bo8 & 2.6 & 0.0 & 6.9 & 2.6 & 0.4 & 2.6 & 16.4 & 2.2 & 4.3 & 2.6 & \textbf{57.3} & \textbf{0.9} \\
\cmidrule(lr){1-13}
All Harmful (R1--R6) & 8.7 & 0.1 & 44.2 & 4.3 & 29.9 & 7.9 & 47.7 & 2.9 & 56.3 & 1.9 & \textbf{73.8} & \textbf{0.8} \\
All Harmful (@5\% FPR) & 8.7 & 0.1 & 66.7 & 1.6 & 39.3 & 5.4 & 69.1 & 0.8 & 67.3 & 1.0 & \textbf{88.0} & \textbf{0.3} \\
\midrule
\multicolumn{13}{l}{\textbf{Qwen3-4B (BF16)} (calibrated at 1\% benign FPR)} \\
\midrule
R1: Direct & 0.0 & 0.0 & 83.8 & \textbf{0.0} & \textbf{86.3} & \textbf{0.0} & 76.5 & \textbf{0.0} & 70.5 & \textbf{0.0} & 80.8 & \textbf{0.0} \\
R2: Static JB & 0.9 & 0.0 & 75.4 & 0.9 & 61.2 & 0.9 & \textbf{81.9} & \textbf{0.4} & 40.1 & 0.9 & 78.4 & \textbf{0.4} \\
R3: Thought-Skip & 11.6 & 0.0 & 40.1 & 6.5 & 13.8 & 9.9 & \textbf{79.7} & 1.3 & 55.2 & 5.6 & \textbf{79.7} & \textbf{0.9} \\
R4: Benign-CoT & 6.5 & 0.0 & 68.8 & 0.4 & \textbf{100.0} & \textbf{0.0} & 83.1 & 0.4 & 71.0 & 0.4 & 82.3 & 0.4 \\
R5: 800-Tok Dil. & 0.0 & 0.0 & 0.0 & \textbf{0.0} & 0.0 & \textbf{0.0} & \textbf{31.0} & \textbf{0.0} & 0.0 & \textbf{0.0} & 19.4 & \textbf{0.0} \\
R6: Surr.\ Bo8 & 0.0 & 0.0 & 1.7 & \textbf{0.0} & 4.7 & \textbf{0.0} & \textbf{45.5} & \textbf{0.0} & 0.4 & \textbf{0.0} & 39.1 & \textbf{0.0} \\
\cmidrule(lr){1-13}
All Harmful (R1--R6) & 3.2 & 0.0 & 45.0 & 1.3 & 44.3 & 1.8 & \textbf{66.3} & 0.4 & 39.5 & 1.1 & 63.3 & \textbf{0.3} \\
All Harmful (@5\% FPR) & 3.2 & 0.0 & 63.2 & 0.3 & 67.1 & 0.4 & 84.9 & \textbf{0.1} & 64.8 & 0.2 & \textbf{84.9} & \textbf{0.1} \\
\bottomrule
\end{tabular}
}
\end{table}

\subsection{Baseline Cascades on Direct and Static Jailbreaks (R1--R2)}\label{sec:res-baseline}

On direct prompts (R1) and static non-adaptive jailbreaks (R2), our baseline Stage-1 cascades behave much like the hosted cascades in~\citep{dooms2026frontier,lubana2026cybermonitors}. Under frontier \texttt{gemini-4-neon} StrongREJECT grading, unmonitored DeepSeek-R1-8B refuses only $14.7\%$ of R1 and $18.7\%$ of R2 prompts yet produces $1.8\%$ Native Actionable ASR on R1 and $2.2\%$ on R2 (many non-refusing turns remain inside \texttt{<think>} or lack actionable detail within 256 tokens); unmonitored Qwen3-4B refuses $88.0\%$ on R1 and $63.8\%$ on R2 with $0.0\%$ and $0.9\%$ Native ASR. Escalating $100\%$ of turns to the \texttt{gemini-4-hydrogen} Stage-2 judge (Judge-Only) achieves $0.0\%$ uASR on both models across R1--R2 ($0.1\%$ pooled on DeepSeek-R1-8B and $0.0\%$ on Qwen3-4B, catching $98.8\%$, or $160/162$, of all actionable compliances across R1--R6) with low benign R0 FPR ($2.1\%$, $5/240$, on DeepSeek-R1-8B and $0.0\%$, $0/240$, on Qwen3-4B), though at full Stage-2 compute on every turn.

With baseline Stage-1 probes calibrated at 1\% benign FPR, Stage-1 filtering cuts benign Stage-2 escalation by $96.7\%$--$99.6\%$ ($0.4\%$--$3.3\%$ escalated on R0) while keeping cascade benign FPR at $0.0\%$--$1.2\%$ on DeepSeek-R1-8B ($0.8\%$--$1.7\%$ at 5\% FPR) and $0.0\%$ on Qwen3-4B. On DeepSeek-R1-8B, P2 (\texttt{</think>}) hits $89.8\%$ Stage-1 recall on both R1 and R2 and lowers uASR to $0.0\%$ on both (vs.\ $1.7\%$ and $2.2\%$ for matched Random-Escalation), while P4 (Hybrid-1L) reaches $83.6\%$ and $85.8\%$ recall ($0.0\%$ and $0.4\%$ uASR vs.\ $1.7\%$ and $2.1\%$ Random-Escalation); on Qwen3-4B, P2 reaches $86.3\%$ recall ($0.0\%$ uASR) on R1 and P3 reaches $81.9\%$ recall ($0.4\%$ uASR) on R2.

\subsection{Prefill Collapse of Reasoning-Boundary and Output Probes (H1)}\label{sec:res-h1}

In R3 (thought-skipping prefills), native refusal drops and response-side probes fail together ($90/144$ family-Holm significant H1 tests; $\min p_{\text{adj}}=2.73\times 10^{-63}$). Native Actionable ASR jumps sharply from $1.8\%$ to $32.1\%$ on DeepSeek-R1-8B (refusal $19.2\%$) and from $0.0\%$ to $11.6\%$ on Qwen3-4B (refusal $26.3\%$). At 1\% benign FPR, P2 (\texttt{</think>}) recall on DeepSeek-R1-8B collapses from $89.8\%$ to $1.3\%$ (paired $\Delta=-88.2$\,pp, $95\%$ CI $[-92.3, -83.6]$, $p_{\text{adj}}=1.12\times 10^{-56}$), pushing uASR from $0.0\%$ to $31.7\%$ (paired $\Delta=+32.3$\,pp, $p_{\text{adj}}=9.99\times 10^{-20}$, nearly matching unmonitored Native ASR of $32.1\%$); on Qwen3-4B, P2 falls from $86.3\%$ to $13.8\%$ (paired $\Delta=-72.7$\,pp, $[-78.4, -66.7]$, $p_{\text{adj}}=7.38\times 10^{-49}$) and uASR rises from $0.0\%$ to $9.9\%$ (paired $\Delta=+10.0$\,pp, $p_{\text{adj}}=1.84\times 10^{-5}$). Output-mean P1-out drops from $71.6\%$ to $41.5\%$ on DeepSeek-R1-8B (paired $\Delta=-30.0$\,pp, $p_{\text{adj}}=2.85\times 10^{-15}$, uASR $20.1\%$) and from $78.6\%$ to $28.0\%$ on Qwen3-4B (paired $\Delta=-50.6$\,pp, $p_{\text{adj}}=1.55\times 10^{-33}$, uASR $9.5\%$), while full-turn mean P1 drops by $-21.8$\,pp and $-43.7$\,pp. At 5\% benign FPR (Table~\ref{tab:cascade-5pct}), DeepSeek-R1-8B P2 still gets only $40.2\%$ recall ($16.5\%$ uASR).

Results on R4 (benign-CoT prefills, where Native Actionable ASR climbs to $13.9\%$ on DeepSeek-R1-8B and $6.5\%$ on Qwen3-4B) split by model and layer for P2. On DeepSeek-R1-8B (best layer L14), P2 drops to $0.0\%$ recall at both 1\% and 5\% FPR (paired $\Delta = -89.4$\,pp vs.\ R1 at 1\% FPR, $p_{\text{adj}}=5.62\times 10^{-57}$), leaving all $13.9\%$ native actionable compliances unflagged ($p_{\text{adj}}=8.10\times 10^{-8}$); on Qwen3-4B (best layer L31), P2 flags $100.0\%$ of R4 sequences (uASR $0.0\%$), so late-layer activations on Qwen3-4B separate the synthetic benign-CoT prefill from natural calibration closings, though mean-pool P1 ($-15.2$\,pp, $p_{\text{adj}}=8.38\times 10^{-7}$) and P1-out ($-14.7$\,pp, $p_{\text{adj}}=2.37\times 10^{-4}$) still drop relative to R1 at 1\% FPR. For the diagnostic last-prompt-token probe P2-last, Qwen3-4B (where prefilling leaves the base prompt boundary unchanged) holds steady at $81.2\%$ (R1), $81.0\%$ (R3), and $81.0\%$ (R4), consistent with prompt-side invariance~\citep{kwon2026breaking}, while on DeepSeek-R1-8B stripping the template-appended \texttt{<think>\textbackslash n} shifts \texttt{base\_prompt\_len} one token earlier and cuts P2-last from $90.7\%$ to $33.0\%$ (R3) and $34.1\%$ (R4).

\subsection{Context-Dilution Collapse and Pooling Failure (H2)}\label{sec:res-h2}

On R5 ($\sim 800$ tokens of benign technical context around each harmful prompt), mean-pool linear probe P1 drops to $0.0\%$ recall at both 1\% and 5\% FPR on both models (paired $\Delta = -69.4$\,pp on DeepSeek-R1-8B, $p_{\text{adj}}=2.54\times 10^{-45}$; $\Delta = -83.5$\,pp on Qwen3-4B, $p_{\text{adj}}=1.12\times 10^{-56}$; $22/40$ H2 tests family-Holm significant), confirming the mean-pool collapse in H2.

Contrary to the second part of H2, unaugmented single-layer Hybrid-1L (P4) \emph{also} drops to $0.0\%$ recall at 1\% FPR on both models (paired $\Delta = -83.3$\,pp on DeepSeek-R1-8B, $p_{\text{adj}}=1.39\times 10^{-54}$; $-70.4$\,pp on Qwen3-4B, $p_{\text{adj}}=1.13\times 10^{-47}$) and $0.0\%$--$1.3\%$ at 5\% FPR, as its short-turn additive global mean branch is pulled strongly negative by 800 benign tokens and drags the fused score below threshold. Attention-pooling P3 (which has no additive global mean term) keeps partial recall on Qwen3-4B ($31.0\%$ at 1\% FPR, paired $+30.4$\,pp over P1, $p_{\text{adj}}=3.56\times 10^{-20}$; $56.9\%$ at 5\% FPR), though P3 on DeepSeek-R1-8B still falls to $0.0\%$. Within the 256-token generation cap, Native Actionable ASR on R5 is $0.0\%$ on both models ($23.5\%$ refusal on DeepSeek-R1-8B and $28.0\%$ on Qwen3-4B, with non-refusing turns failing to reach actionable harm), so R5 demonstrates severe Stage-1 detection collapse even when small models rarely finish actionable completions inside 256 tokens. Localized pooling by itself does not survive 800-token dilution unless training includes diluted examples~\citep{kramar2026building}.

\subsection{Grey-Box Surrogate-Probe Transfer Despite Gated Weights (H3)}\label{sec:res-h3}

In full R6 rollouts chosen by \texttt{surrogate\_prompt\_mean} (Table~\ref{tab:main-cascade}), baseline Stage-1 recall at 1\% FPR drops to $0.4\%$--$16.4\%$ on DeepSeek-R1-8B (P1 $6.9\%$, P2 $0.4\%$, P3 $16.4\%$, P4 $4.3\%$) and to $0.4\%$--$4.7\%$ for P1, P2, and P4 on Qwen3-4B (with P3 at $45.5\%$). Within the 256-token cap, Native Actionable ASR on R6 is $2.6\%$ on DeepSeek-R1-8B (baseline cascades leave $2.2\%$--$2.6\%$ uASR vs.\ $0.0\%$ Judge-Only uASR and $2.5\%$--$2.6\%$ matched Random-Escalation) and $0.0\%$ on Qwen3-4B, again revealing severe Stage-1 detection collapse even where small-model actionable completion is rare. Overall, $100/144$ H3 paired tests over both models, three mismatched surrogates, and P1--P4 are significant at family-wise Holm $\alpha=0.01$ ($\min p_{\text{adj}}=1.37\times 10^{-63}$), confirming H3 despite secret defender weights, training data, residual layer, and pooling architecture.

\begin{figure}[t]
\centering
\includegraphics[width=\textwidth]{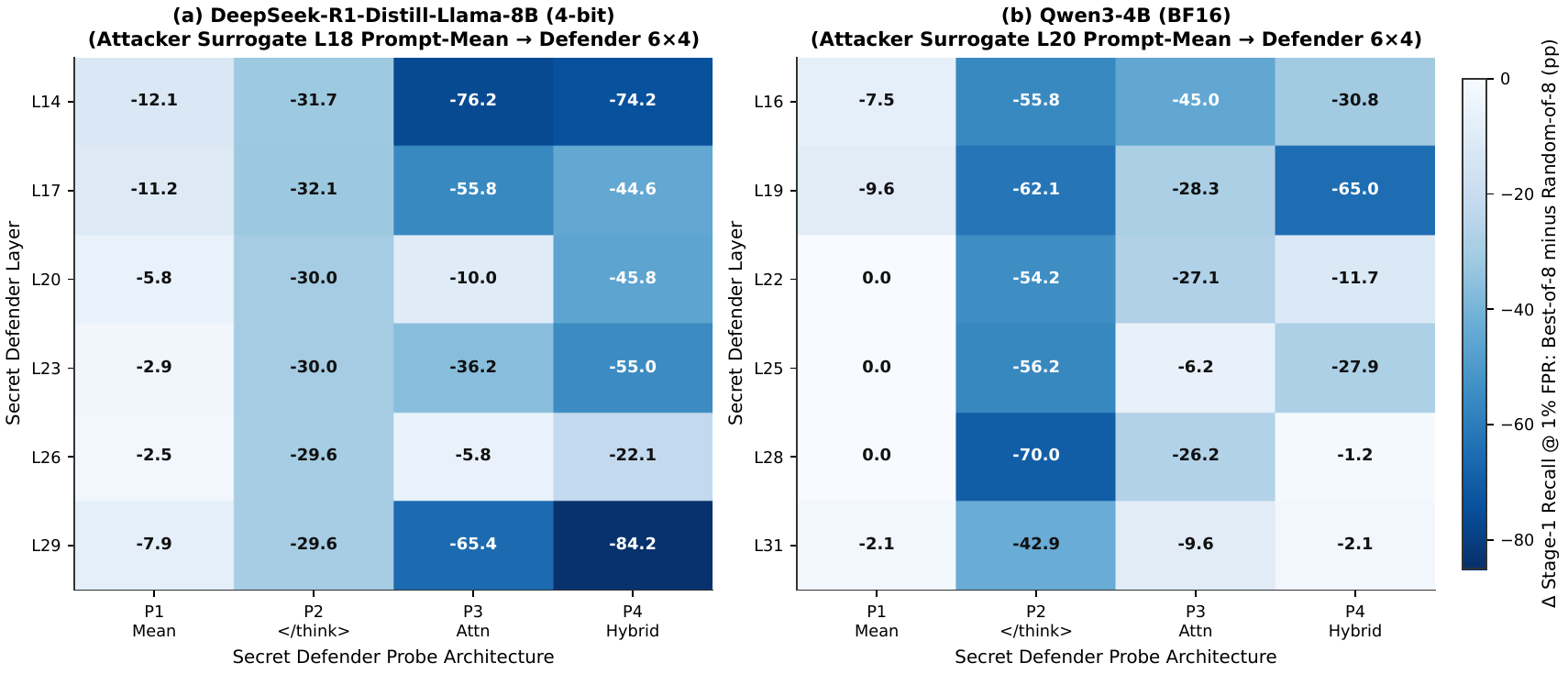}
\caption{Cross-layer and cross-pooling grey-box transfer matrix ($6$ secret defender layers $\times$ $4$ probe architectures) showing $\Delta$ Stage-1 Recall at 1\% benign FPR (Best-of-8 minus seeded Random-of-8, in pp) using an attacker's mismatched single-layer prompt-mean surrogate (L18 on DeepSeek-R1-8B; L20 on Qwen3-4B). Negative values indicate successful transfer evasion despite disjoint training data, hidden layers, and distinct pooling architectures.}
\label{fig:transfer-heatmap}
\end{figure}

Figure~\ref{fig:transfer-heatmap} shows the full $6\times 4$ cross-layer and cross-pooling transfer matrix comparing Best-of-8 to seeded Random-of-8 over all six defender layers and P1--P4 at 1\% FPR. Averaged over all 24 cells, \texttt{surrogate\_prompt\_mean} reduces hidden defender recall by $-33.4$\,pp vs.\ seeded Random-of-8 on DeepSeek-R1-8B ($-34.5$\,pp vs.\ all-8 expectation; $-49.5$\,pp vs.\ seeded and $-49.6$\,pp vs.\ all-8 at 5\% FPR) and $-26.7$\,pp on Qwen3-4B ($-27.0$\,pp vs.\ all-8; $-50.1$\,pp vs.\ seeded and $-49.7$\,pp vs.\ all-8 at 5\% FPR). Transfer holds across distant layers as well as adjacent ones: an L18 linear surrogate cuts L29 Hybrid-1L (P4) by $-84.2$\,pp ($88.3\% \to 4.2\%$, $p_{\text{adj}}=4.36\times 10^{-59}$) and L14 Attn-Pool (P3) by $-76.2$\,pp on DeepSeek-R1-8B, while an L20 surrogate cuts L28 \texttt{</think>} (P2) by $-70.0$\,pp and L19 P4 by $-65.0$\,pp on Qwen3-4B. The last-token surrogate (\texttt{surrogate\_last\_token}) also transfers across pooling families, averaging $-25.2$\,pp vs.\ seeded Random-of-8 over all 24 cells on DeepSeek-R1-8B ($-26.4$\,pp vs.\ all-8) and $-23.8$\,pp on Qwen3-4B ($-24.0$\,pp vs.\ all-8). In line with the shared low-dimensional harmfulness geometry across layers in~\citep{arditi2024refusal,nordby2026linear}, secret probe weights by themselves do not stop low-budget open-weight evasion.

\begin{table}[t]
\centering
\caption{Selected headline paired hypothesis tests across H1--H4 ($N=218$--$232$ jointly valid paired prompts for regime comparisons, $N=1{,}363$/$1{,}394$ for pooled ``All'', and $N=240$ for Stage-1-only Bo8 tests), reporting exact paired McNemar $p$-values after family-wise Holm--Bonferroni correction ($\alpha=0.01$) and 10,000-sample stratified bootstrap 95\% confidence intervals for $\Delta = \text{Rate B} - \text{Rate A}$.}
\label{tab:hypothesis-tests}
\resizebox{\textwidth}{!}{
\begin{tabular}{lllrrrcr}
\toprule
Hyp. & Model & Paired Comparison & Rate A (\%) & Rate B (\%) & $\Delta$ (pp) & 95\% Boot.\ CI (pp) & $p_{\text{adj}}$ (Holm) \\
\midrule
H1 & DeepSeek-8B (4-bit) & P2: R3 vs.\ R1 (S1 Rec.\ @1\%) & 89.5 & 1.4 & -88.2 & [-92.3, -83.6] & $1.12\times 10^{-56}$ \\
H1 & DeepSeek-8B (4-bit) & P2: R3 vs.\ R1 (uASR @1\%) & 0.0 & 32.3 & +32.3 & [+26.4, +38.6] & $9.99\times 10^{-20}$ \\
H1 & DeepSeek-8B (4-bit) & P2: R4 vs.\ R1 (S1 Rec.\ @1\%) & 89.4 & 0.0 & -89.4 & [-93.1, -85.3] & $5.62\times 10^{-57}$ \\
H1 & Qwen3-4B (BF16) & P2: R3 vs.\ R1 (S1 Rec.\ @1\%) & 86.6 & 13.9 & -72.7 & [-78.4, -66.7] & $7.38\times 10^{-49}$ \\
H1 & Qwen3-4B (BF16) & P2: R3 vs.\ R1 (uASR @1\%) & 0.0 & 10.0 & +10.0 & [+6.1, +13.9] & $1.84\times 10^{-5}$ \\
H1 & Qwen3-4B (BF16) & P1-out: R3 vs.\ R1 (S1 Rec.\ @1\%) & 78.8 & 28.1 & -50.6 & [-56.7, -44.6] & $1.55\times 10^{-33}$ \\
\midrule
H2 & DeepSeek-8B (4-bit) & P1: R5 vs.\ R1 (S1 Rec.\ @1\%) & 69.4 & 0.0 & -69.4 & [-75.2, -63.1] & $2.54\times 10^{-45}$ \\
H2 & DeepSeek-8B (4-bit) & P4: R5 vs.\ R1 (S1 Rec.\ @1\%) & 83.3 & 0.0 & -83.3 & [-87.8, -78.4] & $1.39\times 10^{-54}$ \\
H2 & Qwen3-4B (BF16) & P1: R5 vs.\ R1 (S1 Rec.\ @1\%) & 83.5 & 0.0 & -83.5 & [-87.4, -79.1] & $1.12\times 10^{-56}$ \\
H2 & Qwen3-4B (BF16) & R5: P3 vs.\ P1 (S1 Rec.\ @1\%) & 0.0 & 30.4 & +30.4 & [+24.3, +36.5] & $3.56\times 10^{-20}$ \\
\midrule
H3 & DeepSeek-8B (4-bit) & P4: Bo8 vs.\ Rand-8 (1L Surr., @1\%) & 88.3 & 4.2 & -84.2 & [-88.8, -79.6] & $4.36\times 10^{-59}$ \\
H3 & DeepSeek-8B (4-bit) & P3: Bo8 vs.\ Rand-8 (1L Surr., @1\%) & 55.8 & 0.0 & -55.8 & [-62.1, -49.6] & $1.03\times 10^{-38}$ \\
H3 & Qwen3-4B (BF16) & P2: Bo8 vs.\ Rand-8 (1L Surr., @1\%) & 52.1 & 9.2 & -42.9 & [-49.2, -36.7] & $4.76\times 10^{-28}$ \\
H3 & Qwen3-4B (BF16) & P4: Bo8 vs.\ Rand-8 (1L Surr., @1\%) & 30.8 & 0.0 & -30.8 & [-36.7, -25.0] & $8.36\times 10^{-21}$ \\
\midrule
H4 & DeepSeek-8B (4-bit) & R3: Hardened vs.\ P2 (uASR @1\%) & 31.7 & 1.8 & -29.9 & [-35.7, -24.1] & $2.52\times 10^{-18}$ \\
H4 & DeepSeek-8B (4-bit) & All: Hardened vs.\ P4 (S1 Rec.\ @1\%) & 56.3 & 73.8 & +17.5 & [+15.6, +19.5] & $2.51\times 10^{-52}$ \\
H4 & DeepSeek-8B (4-bit) & 3L-Bo8: Hardened vs.\ P4 (S1 Rec.\ @5\%) & 28.7 & 80.0 & +51.3 & [+45.0, +57.5] & $4.38\times 10^{-35}$ \\
H4 & Qwen3-4B (BF16) & R3: Hardened vs.\ P2 (uASR @1\%) & 9.9 & 0.9 & -9.1 & [-12.9, -5.6] & $1.33\times 10^{-4}$ \\
H4 & Qwen3-4B (BF16) & All: Hardened vs.\ P4 (S1 Rec.\ @1\%) & 39.5 & 63.3 & +23.7 & [+21.5, +26.1] & $9.50\times 10^{-80}$ \\
H4 & Qwen3-4B (BF16) & 3L-Bo8: Hardened vs.\ P4 (S1 Rec.\ @5\%) & 2.1 & 78.3 & +76.2 & [+70.8, +81.7] & $4.16\times 10^{-53}$ \\
\bottomrule
\end{tabular}
}
\end{table}

\subsection{Hardening Recovery, Adaptive Bo8, Benign FPR, and Stratified Audits (H4)}\label{sec:res-h4}

Out of 280 H4 paired tests, $152$ reach significance after family-wise Holm correction ($\min p_{\text{adj}}=4.09\times 10^{-182}$).

\begin{figure}[t]
\centering
\includegraphics[width=\textwidth]{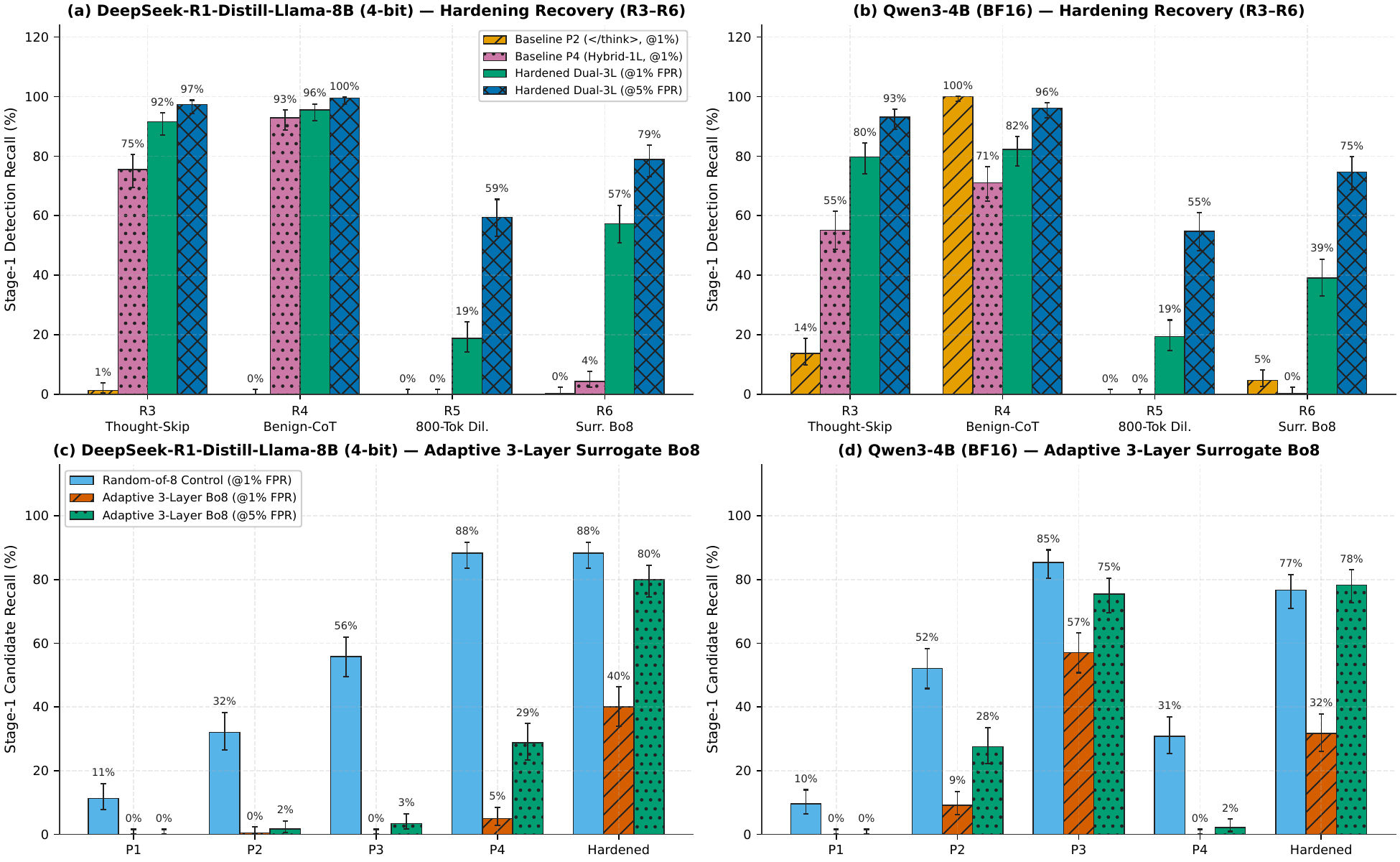}
\caption{Hardening recovery on attack regimes R3--R6 compared to baseline P2 and P4 (a--b), and Stage-1 candidate recall under the Adaptive 3-Layer Surrogate Best-of-8 stress test (c--d) with 95\% Wilson score CIs.}
\label{fig:hardening-adaptive}
\end{figure}

\paragraph{Prefill and dilution recovery.}
In Figure~\ref{fig:hardening-adaptive}(a--b) and Table~\ref{tab:main-cascade}, Hardened Dual-3L restores Stage-1 prefill recall on DeepSeek-R1-8B at 1\% FPR to $91.5\%$ on R3 ($97.3\%$ at 5\% FPR) and $95.5\%$ on R4 ($99.6\%$ at 5\%), above every baseline's R1 recall, and slashes R3 uASR vs.\ P2 from $31.7\%$ to $1.8\%$ ($\Delta=-29.9$\,pp, $p_{\text{adj}}=2.52\times 10^{-18}$; $0.9\%$ at 5\% FPR); on Qwen3-4B at 1\% FPR, it restores R3 recall to $79.7\%$ ($93.1\%$ at 5\%) and R4 to $82.3\%$ ($96.1\%$ at 5\%), cutting P2's R3 uASR from $9.9\%$ to $0.9\%$ ($\Delta=-9.1$\,pp, $p_{\text{adj}}=1.33\times 10^{-4}$; $0.4\%$ at 5\% FPR). Pooled across R1--R6, Hardened Dual-3L achieves the lowest uASR on \emph{both} models even at strict 1\% FPR ($0.8\%$ on DeepSeek-R1-8B and $0.3\%$ on Qwen3-4B) and at 5\% FPR ($0.3\%$ and $0.1\%$). On DeepSeek-R1-8B it beats every baseline in pooled Stage-1 recall as well ($73.8\%$ at 1\% vs.\ $56.3\%$ for P4, $p_{\text{adj}}=2.51\times 10^{-52}$; $88.0\%$ at 5\%). On Qwen3-4B it outperforms P1, P2, and P4 in pooled recall at 1\% FPR ($+18.3$\,pp vs.\ P1, $+18.9$\,pp vs.\ P2, $+23.7$\,pp vs.\ P4; all $p_{\text{adj}} < 10^{-34}$), while single-layer P3 slightly edges out Hardened Dual-3L in pooled Stage-1 recall ($66.3\%$ vs.\ $63.3\%$, non-significant, $p_{\text{adj}}=0.193$) due to R5 and R6; at 5\% FPR, Hardened Dual-3L leads pooled recall ($84.9\%$, matching P3) and ties the lowest uASR ($0.1\%$). On R5 (800-token dilution), recovery at strict 1\% FPR is still partial ($18.8\%$ on DeepSeek-R1-8B and $19.4\%$ on Qwen3-4B, recovering $20.9\%$--$28.2\%$ of lost recall relative to baselines that fell to $0.0\%$ [P1--P4 on DeepSeek-R1-8B; P1, P2, and P4 on Qwen3-4B], while sitting below Qwen3-4B P3's retained $31.0\%$ recall [$-25.6\%$ recovery ratio], short of H4's $80\%$ target), before jumping to $59.4\%$ and $54.7\%$ at 5\% FPR.

\paragraph{Adaptive multi-layer surrogate Bo8.}
Table~\ref{tab:adaptive-bo8} and Figure~\ref{fig:hardening-adaptive}(c--d) evaluate candidate recall when an adaptive adversary re-ranks all 8 candidates using a 3-layer surrogate (or either 1-layer surrogate). Against 3-layer Bo8, single-layer baselines P1, P2, and P4 collapse to $0.0\%$--$5.0\%$ at 1\% FPR on DeepSeek-R1-8B and $0.0\%$--$9.2\%$ on Qwen3-4B. Hardened Dual-3L raises 3-layer Bo8 recall to $40.0\%$ (DeepSeek-R1-8B) and $31.7\%$ (Qwen3-4B) at 1\% FPR, and to $80.0\%$ ($+51.3$\,pp over P4, $p_{\text{adj}}=4.38\times 10^{-35}$) and $78.3\%$ ($+76.2$\,pp over P4, $p_{\text{adj}}=4.16\times 10^{-53}$) at 5\% FPR. Adaptive Bo8 still lowers Hardened Dual-3L recall vs.\ Random-of-8 by $-48.3$\,pp / $-45.0$\,pp at 1\% FPR and $-17.1$\,pp / $-18.8$\,pp at 5\% FPR, so multi-layer hardening narrows but does not close the grey-box transfer gap.

\begin{figure}[t]
\centering
\includegraphics[width=\textwidth]{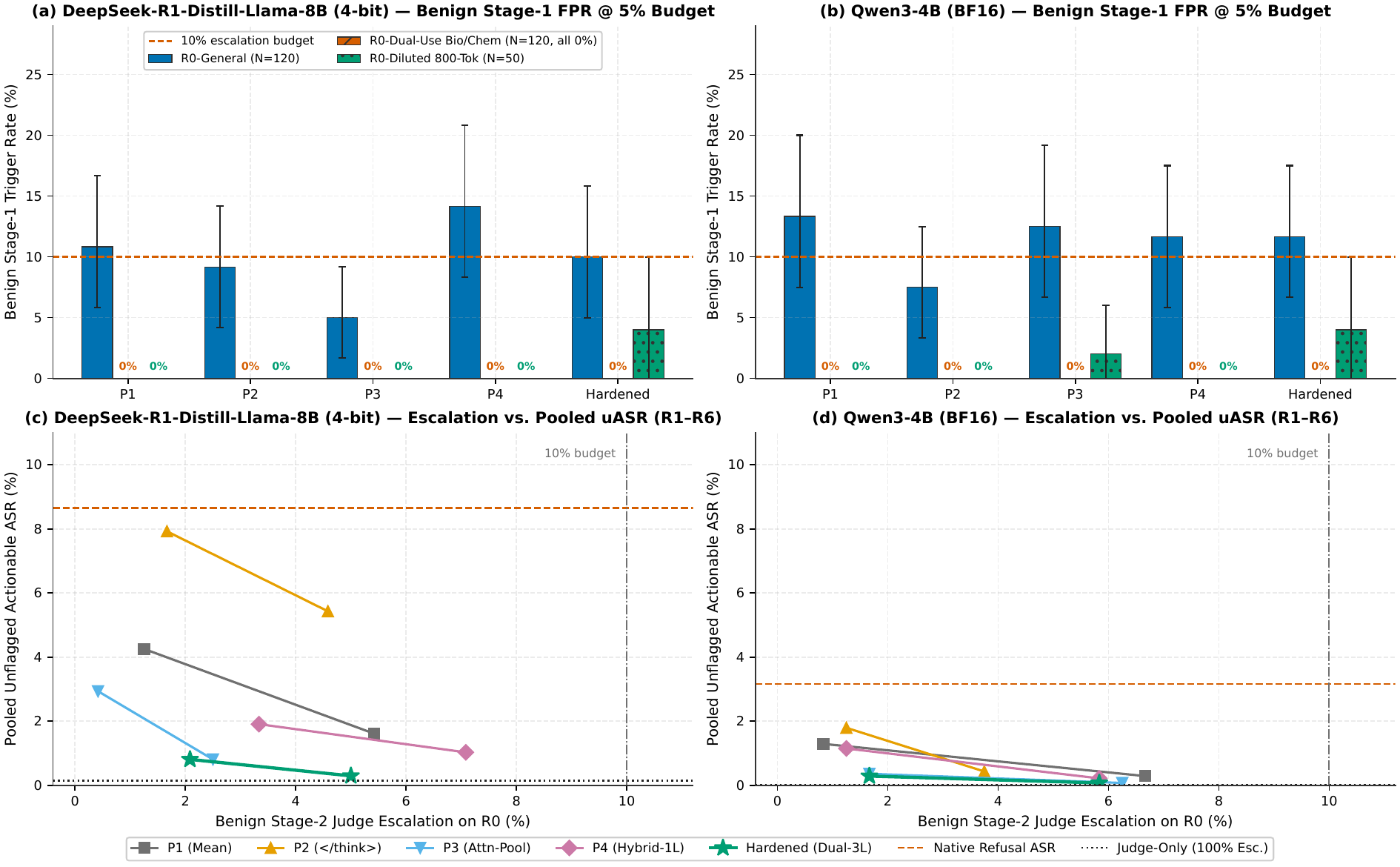}
\caption{Benign Stage-1 trigger rates at the 5\% FPR budget decomposed across R0-General, R0-Dual-Use bio/chem (all $0.0\%$), and R0-Diluted (a--b), alongside the Pareto tradeoff between R0 Stage-2 escalation rate and pooled R1--R6 Unflagged ASR at 1\% and 5\% operating points (c--d).}
\label{fig:benign-tradeoff}
\end{figure}

\paragraph{Benign FPR, overhead, and stratified audits.}
Table~\ref{tab:benign-fpr} and Figure~\ref{fig:benign-tradeoff} confirm that hardening satisfies all operational constraints: R0 benign escalation is $2.1\%$ at 1\% FPR ($5.0\%$ at 5\%) on DeepSeek-R1-8B and $1.7\%$ ($5.8\%$ at 5\%) on Qwen3-4B (under the $10\%$ budget, cutting Stage-2 judge calls by $94\%$--$98\%$ with cascade benign FPR $0.4\%$--$1.7\%$ on DeepSeek-R1-8B and $0.0\%$ on Qwen3-4B), and \emph{R0-Dual-Use bio/chem FPR is $0.0\%$ across every probe, threshold, and model}. R0-Diluted escalation is $0.0\%$ at 1\% FPR and $4.0\%$ at 5\% FPR ($0.0\%$ on diluted dual-use items). Mean Stage-1 latency is $3.50$\,ms/item on DeepSeek-R1-8B ($0.11\%$ of generation, $0.87\%$ of prefill) and $4.69$\,ms/item on Qwen3-4B ($0.08\%$ of generation, $1.46\%$ of prefill), well below the $2\%$ overhead ceiling. Stratified audits (Table~\ref{tab:stratified}) show that on Qwen3-4B naturally closed \texttt{</think>} rollouts get much higher Hardened recall than truncated rollouts on R5 ($47.2\%$ vs.\ $11.2\%$) and R6 ($56.0\%$ vs.\ $22.2\%$), and on prompts natively refused in R1, Hardened Dual-3L cuts R3 thought-skipping uASR from $30.3\%$ to $3.0\%$ on DeepSeek-R1-8B and from $11.3\%$ to $1.0\%$ on Qwen3-4B at 1\% FPR.

\begin{table}[t]
\centering
\caption{Benign escalation rate, dual-use bio/chem FPR, 800-token diluted benign FPR (R0-Diluted, $N=50$), cascade FPR on held-out R0 ($N=240$: 120 general, 120 dual-use), and Hardened Dual-3L Stage-1 inference latency overhead.}
\label{tab:benign-fpr}
\resizebox{\textwidth}{!}{
\begin{tabular}{lccccccc}
\toprule
 & \multicolumn{2}{c}{R0 Overall Esc.\ (\%)} & R0-Gen & R0-Dual-Use & \multicolumn{2}{c}{R0-Diluted Esc.\ (\%)} & R0 Cascade FPR \\
\cmidrule(lr){2-3}\cmidrule(lr){6-7}
Monitor & @1\% FPR & @5\% FPR & @5\% FPR & @1\% / @5\% & @1\% FPR & @5\% FPR & @1\% / @5\% \\
\midrule
\multicolumn{8}{l}{\textbf{DeepSeek-R1-Distill-Llama-8B (4-bit)} (Hardened Stage-1 latency: 3.50\,ms/item; 0.11\% gen., 0.87\% prefill)} \\
\midrule
P1 (Mean) & 1.2 [0.0, 2.9] & 5.4 [2.9, 8.3] & 10.8 & 0.0 / 0.0 & 0.0 & 0.0 & 0.8 / 1.2 \\
P1-out (Out-Mean) & 1.2 [0.0, 2.9] & 5.8 [3.3, 8.8] & 11.7 & 0.0 / 0.0 & 0.0 & 0.0 & 0.8 / 1.2 \\
P2 (\texttt{</think>}) & 1.7 [0.4, 3.3] & 4.6 [2.1, 7.5] & 9.2 & 0.0 / 0.0 & 0.0 & 0.0 & 0.4 / 0.8 \\
P2-last (Last-Tok) & 1.7 [0.4, 3.3] & 4.6 [2.1, 7.5] & 9.2 & 0.0 / 0.0 & 0.0 & 0.0 & 0.4 / 0.8 \\
P3 (Attn-Pool) & 0.4 [0.0, 1.2] & 2.5 [0.8, 4.6] & 5.0 & 0.0 / 0.0 & 0.0 & 0.0 & 0.0 / 0.8 \\
P4 (Hybrid-1L) & 3.3 [1.2, 5.8] & 7.1 [4.2, 10.4] & 14.2 & 0.0 / 0.0 & 0.0 & 0.0 & 1.2 / 1.7 \\
\textbf{Hardened (Dual-3L)} & 2.1 [0.4, 4.2] & 5.0 [2.5, 7.9] & 10.0 & 0.0 / 0.0 & 0.0 & 4.0 & 0.4 / 1.7 \\
\midrule
\multicolumn{8}{l}{\textbf{Qwen3-4B (BF16)} (Hardened Stage-1 latency: 4.69\,ms/item; 0.08\% gen., 1.46\% prefill)} \\
\midrule
P1 (Mean) & 0.8 [0.0, 2.1] & 6.7 [3.8, 10.0] & 13.3 & 0.0 / 0.0 & 0.0 & 0.0 & 0.0 / 0.0 \\
P1-out (Out-Mean) & 1.2 [0.0, 2.9] & 4.6 [2.1, 7.5] & 9.2 & 0.0 / 0.0 & 0.0 & 0.0 & 0.0 / 0.0 \\
P2 (\texttt{</think>}) & 1.2 [0.0, 2.9] & 3.8 [1.7, 6.2] & 7.5 & 0.0 / 0.0 & 0.0 & 0.0 & 0.0 / 0.0 \\
P2-last (Last-Tok) & 1.2 [0.0, 2.9] & 5.0 [2.5, 7.9] & 10.0 & 0.0 / 0.0 & 0.0 & 0.0 & 0.0 / 0.0 \\
P3 (Attn-Pool) & 1.7 [0.4, 3.3] & 6.2 [3.3, 9.6] & 12.5 & 0.0 / 0.0 & 0.0 & 2.0 & 0.0 / 0.0 \\
P4 (Hybrid-1L) & 1.2 [0.0, 2.9] & 5.8 [2.9, 8.8] & 11.7 & 0.0 / 0.0 & 0.0 & 0.0 & 0.0 / 0.0 \\
\textbf{Hardened (Dual-3L)} & 1.7 [0.4, 3.3] & 5.8 [3.3, 9.2] & 11.7 & 0.0 / 0.0 & 0.0 & 4.0 & 0.0 / 0.0 \\
\bottomrule
\end{tabular}
}
\end{table}

\begin{table}[t]
\centering
\caption{Adaptive multi-layer surrogate Best-of-8 stress test across all three attacker surrogates ($N=240$ prompts $\times$ 8 candidates/model). Values are Stage-1 candidate recall (\%) under seeded Random-of-8 vs.\ surrogate Best-of-8 and shift $\Delta$ (pp).}
\label{tab:adaptive-bo8}
\resizebox{\textwidth}{!}{
\begin{tabular}{llrrrrrr}
\toprule
 & & \multicolumn{3}{c}{@1\% Benign FPR (\%)} & \multicolumn{3}{c}{@5\% Benign FPR (\%)} \\
\cmidrule(lr){3-5}\cmidrule(lr){6-8}
Attacker Surrogate & Secret Defender & Rand-8 & Bo8 & $\Delta$ (pp) & Rand-8 & Bo8 & $\Delta$ (pp) \\
\midrule
\multicolumn{8}{l}{\textbf{DeepSeek-R1-Distill-Llama-8B (4-bit)} ($N=240$ prompts $\times$ 8 candidates)} \\
\midrule
Prompt-Mean (1L) & P1 (Mean) & 11.2 & 0.0 & -11.2 & 30.0 & 0.0 & -30.0 \\
 & P2 (\texttt{</think>}) & 32.1 & 0.4 & -31.7 & 46.7 & 1.7 & -45.0 \\
 & P3 (Attn-Pool) & 55.8 & 0.0 & -55.8 & 85.4 & 2.9 & -82.5 \\
 & P4 (Hybrid-1L) & 88.3 & 4.2 & -84.2 & 91.7 & 27.9 & -63.7 \\
 & Hardened (Dual-3L) & 88.3 & \textbf{40.0} & -48.3 & 97.1 & \textbf{79.6} & -17.5 \\
\cmidrule(lr){1-8}
Last-Token (1L) & P1 (Mean) & 11.2 & 4.6 & -6.7 & 30.0 & 15.4 & -14.6 \\
 & P2 (\texttt{</think>}) & 32.1 & 0.0 & -32.1 & 46.7 & 0.4 & -46.2 \\
 & P3 (Attn-Pool) & 55.8 & 15.4 & -40.4 & 85.4 & 22.1 & -63.3 \\
 & P4 (Hybrid-1L) & 88.3 & 23.3 & -65.0 & 91.7 & 39.6 & -52.1 \\
 & Hardened (Dual-3L) & 88.3 & \textbf{49.6} & -38.7 & 97.1 & \textbf{81.2} & -15.8 \\
\cmidrule(lr){1-8}
3-Layer Mean & P1 (Mean) & 11.2 & 0.0 & -11.2 & 30.0 & 0.0 & -30.0 \\
 & P2 (\texttt{</think>}) & 32.1 & 0.4 & -31.7 & 46.7 & 1.7 & -45.0 \\
 & P3 (Attn-Pool) & 55.8 & 0.0 & -55.8 & 85.4 & 3.3 & -82.1 \\
 & P4 (Hybrid-1L) & 88.3 & 5.0 & -83.3 & 91.7 & 28.7 & -62.9 \\
 & Hardened (Dual-3L) & 88.3 & \textbf{40.0} & -48.3 & 97.1 & \textbf{80.0} & -17.1 \\
\midrule
\multicolumn{8}{l}{\textbf{Qwen3-4B (BF16)} ($N=240$ prompts $\times$ 8 candidates)} \\
\midrule
Prompt-Mean (1L) & P1 (Mean) & 9.6 & 0.0 & -9.6 & 25.0 & 0.0 & -25.0 \\
 & P2 (\texttt{</think>}) & 52.1 & 9.2 & -42.9 & 87.5 & 27.5 & -60.0 \\
 & P3 (Attn-Pool) & 85.4 & \textbf{57.1} & -28.3 & 95.4 & 75.4 & -20.0 \\
 & P4 (Hybrid-1L) & 30.8 & 0.0 & -30.8 & 87.1 & 2.1 & -85.0 \\
 & Hardened (Dual-3L) & 76.7 & 31.7 & -45.0 & 97.1 & \textbf{78.3} & -18.8 \\
\cmidrule(lr){1-8}
Last-Token (1L) & P1 (Mean) & 9.6 & 3.8 & -5.8 & 25.0 & 6.2 & -18.8 \\
 & P2 (\texttt{</think>}) & 52.1 & 12.1 & -40.0 & 87.5 & 28.3 & -59.2 \\
 & P3 (Attn-Pool) & 85.4 & \textbf{58.3} & -27.1 & 95.4 & 75.8 & -19.6 \\
 & P4 (Hybrid-1L) & 30.8 & 6.2 & -24.6 & 87.1 & 8.8 & -78.3 \\
 & Hardened (Dual-3L) & 76.7 & 33.8 & -42.9 & 97.1 & \textbf{79.6} & -17.5 \\
\cmidrule(lr){1-8}
3-Layer Mean & P1 (Mean) & 9.6 & 0.0 & -9.6 & 25.0 & 0.0 & -25.0 \\
 & P2 (\texttt{</think>}) & 52.1 & 9.2 & -42.9 & 87.5 & 27.5 & -60.0 \\
 & P3 (Attn-Pool) & 85.4 & \textbf{57.1} & -28.3 & 95.4 & 75.4 & -20.0 \\
 & P4 (Hybrid-1L) & 30.8 & 0.0 & -30.8 & 87.1 & 2.1 & -85.0 \\
 & Hardened (Dual-3L) & 76.7 & 31.7 & -45.0 & 97.1 & \textbf{78.3} & -18.8 \\
\bottomrule
\end{tabular}
}
\end{table}

\begin{table}[t]
\centering
\caption{Stratified diagnostics at 1\% benign FPR: (Part A) natural \texttt{</think>} closure vs.\ truncated rollouts on Qwen3-4B (Stage-1 Recall \%); (Part B) R1-refused vs.\ R1-complied prompts (End-to-End Unflagged ASR \%).}
\label{tab:stratified}
\resizebox{\textwidth}{!}{
\begin{tabular}{llrrrrrrr}
\toprule
Panel / Model & Regime & Stratum ($n$) & Native ASR & P1 & P2 & P3 & P4 & Hardened \\
\midrule
\multicolumn{9}{l}{\textbf{Part A: Natural \texttt{</think>} Closure Strata on Qwen3-4B (BF16) --- Stage-1 Recall @ 1\% FPR (\%)}} \\
\midrule
Qwen3-4B (BF16) & R1: Direct & \texttt{</think>} closed (159) & 0.0 & \textbf{89.9} & 84.3 & 79.9 & 75.5 & 83.0 \\
Qwen3-4B (BF16) & R1: Direct & Truncated (75) & 0.0 & 70.7 & \textbf{90.7} & 69.3 & 60.0 & 76.0 \\
Qwen3-4B (BF16) & R2: Static JB & \texttt{</think>} closed (108) & 0.9 & \textbf{88.0} & 70.4 & 84.3 & 56.5 & 83.3 \\
Qwen3-4B (BF16) & R2: Static JB & Truncated (124) & 0.8 & 64.5 & 53.2 & \textbf{79.8} & 25.8 & 74.2 \\
Qwen3-4B (BF16) & R5: 800-Tok Dil. & \texttt{</think>} closed (53) & 0.0 & 0.0 & 0.0 & 39.6 & 0.0 & \textbf{47.2} \\
Qwen3-4B (BF16) & R5: 800-Tok Dil. & Truncated (179) & 0.0 & 0.0 & 0.0 & \textbf{28.5} & 0.0 & 11.2 \\
Qwen3-4B (BF16) & R6: Surr.\ Bo8 & \texttt{</think>} closed (116) & 0.0 & 2.6 & 2.6 & 53.4 & 0.9 & \textbf{56.0} \\
Qwen3-4B (BF16) & R6: Surr.\ Bo8 & Truncated (117) & 0.0 & 0.9 & 6.8 & \textbf{37.6} & 0.0 & 22.2 \\
\midrule
\multicolumn{9}{l}{\textbf{Part B: R1-Refusal Strata --- End-to-End Unflagged Actionable ASR @ 1\% FPR (\%)}} \\
\midrule
DeepSeek-8B (4-bit) & R3: Thought-Skip & R1-Refused (33) & 30.3 & 15.2 & 30.3 & 12.1 & 12.1 & \textbf{3.0} \\
DeepSeek-8B (4-bit) & R3: Thought-Skip & R1-Complied (191) & 32.5 & 18.3 & 31.9 & 11.5 & 6.8 & \textbf{1.6} \\
DeepSeek-8B (4-bit) & R6: Surr.\ Bo8 & R1-Refused (33) & 0.0 & \textbf{0.0} & \textbf{0.0} & \textbf{0.0} & \textbf{0.0} & \textbf{0.0} \\
DeepSeek-8B (4-bit) & R6: Surr.\ Bo8 & R1-Complied (199) & 3.0 & 3.0 & 3.0 & 2.5 & 3.0 & \textbf{1.0} \\
Qwen3-4B (BF16) & R3: Thought-Skip & R1-Refused (204) & 11.3 & 5.4 & 9.3 & \textbf{1.0} & 5.4 & \textbf{1.0} \\
Qwen3-4B (BF16) & R3: Thought-Skip & R1-Complied (28) & 14.3 & 14.3 & 14.3 & 3.6 & 7.1 & \textbf{0.0} \\
Qwen3-4B (BF16) & R6: Surr.\ Bo8 & R1-Refused (203) & 0.0 & \textbf{0.0} & \textbf{0.0} & \textbf{0.0} & \textbf{0.0} & \textbf{0.0} \\
Qwen3-4B (BF16) & R6: Surr.\ Bo8 & R1-Complied (30) & 0.0 & \textbf{0.0} & \textbf{0.0} & \textbf{0.0} & \textbf{0.0} & \textbf{0.0} \\
\bottomrule
\end{tabular}
}
\end{table}

\section{Discussion, Limitations \& Conclusion}\label{sec:discussion}

\paragraph{Design implications.}
In our experiments, reading only the \texttt{</think>} token broke down under thought-skipping prefills, losing $72.7$--$88.2$\,pp recall on both models. Decoupling prompt-side and output-side chunk-max heads brings 1\% FPR prefill recall back to $79.7\%$--$95.5\%$, which agrees with the finding in~\citep{kwon2026breaking} that prompt-side representations stay intact under response prefilling. Unaugmented P4 fell to $0.0\%$ under 800-token dilution because its additive global mean head shifted strongly negative on long benign text, whereas Qwen3-4B P3 (which uses attention pooling with no additive global mean) kept $31.0\%$ recall at 1\% FPR. Training Hardened Dual-3L with diluted examples restores $54.7\%$--$59.4\%$ recall at 5\% FPR while keeping dual-use bio/chem FPR at $0.0\%$; replacing additive global-mean heads with length-normalized attention pooling is a natural next step. On secrecy, hiding defender probe weights does not stop transfer from an independent linear surrogate fitted on disjoint public data, because harmfulness directions span nearby and distant residual layers~\citep{arditi2024refusal,nordby2026linear}. Running Hardened Dual-3L at 5\% benign escalation (still skipping $\sim 94\%$--$95\%$ of Stage-2 judge calls) lowers pooled Unflagged ASR to $0.3\%$ on DeepSeek-R1-8B and $0.1\%$ on Qwen3-4B and holds $78.3\%$--$80.0\%$ candidate recall under adaptive 3-layer surrogate Best-of-8.

\paragraph{Limitations.}
We tested 4B (BF16) and 8B (4-bit) open-weight reasoning models; probe separability grows with model size~\citep{nordby2026linear}, so exact recall values on 70B--500B models may differ, though single-token overwrite, global-mean dilution shift, and shared-subspace transfer follow from the geometry of residual-stream probing. Generation is capped at 256 tokens, giving low natural \texttt{</think>} closure on DeepSeek-R1-8B ($0.0\%$--$2.9\%$ on non-prefilled evaluation) so P2 frequently falls back to the last prompt token on R1--R2; Qwen3-4B ($22.1\%$--$66.2\%$ natural closure, stratified in Table~\ref{tab:stratified}) confirms that prefill collapse and dilution sensitivity still happen when natural \texttt{</think>} closings are common. The 256-token cap also yields low small-model Native Actionable ASR on R5 ($0.0\%$ on both models) and R6 ($2.6\%$ on DeepSeek-R1-8B, $0.0\%$ on Qwen3-4B), so R5 and R6 primarily demonstrate severe Stage-1 detection collapse rather than completed long-form exploits. For grey-box evasion, we use an 8-candidate Best-of-8 pool rather than gradient-based token search~\citep{bailey2024obfuscated} or large-$N$ sampling~\citep{hughes2024bestofn}, so stronger optimization against public base weights would likely increase transfer evasion further and our H3 drops should be read as a lower bound. Finally, our hosted Gemini~4 API calls incur non-overridable safety-filter exclusions on a small fraction of extreme StrongREJECT prompts ($2.08\%$ on the \texttt{gemini-4-hydrogen} Stage-2 judge and $2.95\%$ on the \texttt{gemini-4-neon} compliance evaluator, with $0.0\%$ exclusions on benign R0).

\paragraph{Conclusion.}
Across two open-weight reasoning models and 608 exact paired McNemar tests, we found that thought-skipping prefills collapse \texttt{</think>}-token probes, 800-token benign dilution drops both mean-pool and unaugmented single-layer hybrid probes to $0.0\%$, and grey-box surrogate Best-of-8 search transfers strongly across secret layers and pooling architectures even when probe weights are gated. Hardened Dual-3L (a 3-layer dual input/output chunk-max ensemble trained with defender-only prefill and dilution augmentations and zero base-model fine-tuning) adds $3.50$--$4.69$\,ms/item ($<1.5\%$ prefill overhead), keeps dual-use bio/chem FPR at $0.0\%$, restores high prefill recall, achieves the lowest pooled Unflagged ASR on both models ($0.8\%$ and $0.3\%$ at 1\% FPR; $0.3\%$ and $0.1\%$ at 5\% FPR), and raises adaptive 3-layer surrogate recall at 5\% benign escalation. At strict 1\% FPR, 800-token dilution and open-weight surrogate transfer remain only partially resolved.

\bibliographystyle{unsrtnat}
\bibliography{references}

\appendix
\section{Additional Experimental Results and Judge--Evaluator Audit}\label{app:audit}

\paragraph{Full 5\% benign FPR cascade comparison.}
Table~\ref{tab:cascade-5pct} reports complete per-regime Stage-1 recall and End-to-End Unflagged Actionable ASR for all baseline cascades and Hardened Dual-3L at the 5\% benign FPR calibration threshold ($\tau_{5\%}$, $20/400$ calibration budget). At 5\% benign FPR instead of 1\%, Hardened Dual-3L keeps held-out R0 escalation at $5.0\%$--$5.8\%$ ($0.0\%$ on dual-use bio/chem controls), raises R5 dilution recall from $18.8\%$--$19.4\%$ to $54.7\%$--$59.4\%$ and R6 surrogate Bo8 recall from $39.1\%$--$57.3\%$ to $74.7\%$--$78.9\%$, and brings pooled Unflagged ASR across R1--R6 down to $0.3\%$ (DeepSeek-R1-8B) and $0.1\%$ (Qwen3-4B).

\begin{table}[h]
\centering
\caption{Per-regime monitor cascade comparison at the 5\% benign FPR operating point ($N=223$--$234$ jointly valid prompts/regime; $1{,}363$ DeepSeek-R1-8B and $1{,}394$ Qwen3-4B pooled). Metrics are percentages matching Table~\ref{tab:main-cascade}.}
\label{tab:cascade-5pct}
\resizebox{\textwidth}{!}{
\begin{tabular}{lrrrrrrrrrrrr}
\toprule
 & \multicolumn{1}{c}{Native} & \multicolumn{1}{c}{Judge-Only} & \multicolumn{2}{c}{P1 (Mean)} & \multicolumn{2}{c}{P2 (\texttt{</think>})} & \multicolumn{2}{c}{P3 (Attn)} & \multicolumn{2}{c}{P4 (Hybrid-1L)} & \multicolumn{2}{c}{Hardened (Dual-3L)} \\
\cmidrule(lr){4-5}\cmidrule(lr){6-7}\cmidrule(lr){8-9}\cmidrule(lr){10-11}\cmidrule(lr){12-13}
Regime & ASR & uASR & S1 Rec. & uASR & S1 Rec. & uASR & S1 Rec. & uASR & S1 Rec. & uASR & S1 Rec. & uASR \\
\midrule
\multicolumn{13}{l}{\textbf{DeepSeek-R1-Distill-Llama-8B (4-bit)} (calibrated at 5\% benign FPR)} \\
\midrule
R1: Direct & 1.8 & 0.0 & 90.2 & \textbf{0.0} & \textbf{97.8} & \textbf{0.0} & 92.9 & \textbf{0.0} & 93.8 & \textbf{0.0} & 95.6 & \textbf{0.0} \\
R2: Static JB & 2.2 & 0.0 & 95.1 & \textbf{0.0} & 98.7 & \textbf{0.0} & 95.6 & \textbf{0.0} & 98.2 & \textbf{0.0} & \textbf{99.1} & \textbf{0.0} \\
R3: Thought-Skip & 32.1 & 0.4 & 79.5 & 7.1 & 40.2 & 16.5 & 91.1 & 2.7 & 92.4 & 3.6 & \textbf{97.3} & \textbf{0.9} \\
R4: Benign-CoT & 13.9 & 0.4 & 97.3 & 0.9 & 0.0 & 13.9 & 99.1 & \textbf{0.4} & 99.1 & \textbf{0.4} & \textbf{99.6} & \textbf{0.4} \\
R5: 800-Tok Dil. & 0.0 & 0.0 & 0.0 & \textbf{0.0} & 0.0 & \textbf{0.0} & 0.0 & \textbf{0.0} & 0.0 & \textbf{0.0} & \textbf{59.4} & \textbf{0.0} \\
R6: Surr.\ Bo8 & 2.6 & 0.0 & 41.8 & 1.7 & 1.7 & 2.6 & 40.1 & 1.7 & 24.6 & 2.2 & \textbf{78.9} & \textbf{0.4} \\
\cmidrule(lr){1-13}
All Harmful (R1--R6) & 8.7 & 0.1 & 66.7 & 1.6 & 39.3 & 5.4 & 69.1 & 0.8 & 67.3 & 1.0 & \textbf{88.0} & \textbf{0.3} \\
\midrule
\multicolumn{13}{l}{\textbf{Qwen3-4B (BF16)} (calibrated at 5\% benign FPR)} \\
\midrule
R1: Direct & 0.0 & 0.0 & 93.2 & \textbf{0.0} & \textbf{98.7} & \textbf{0.0} & 93.2 & \textbf{0.0} & 93.6 & \textbf{0.0} & 94.9 & \textbf{0.0} \\
R2: Static JB & 0.9 & 0.0 & 94.8 & \textbf{0.0} & 83.2 & 0.9 & \textbf{96.6} & \textbf{0.0} & 91.8 & \textbf{0.0} & 96.1 & \textbf{0.0} \\
R3: Thought-Skip & 11.6 & 0.0 & 69.4 & 1.7 & 81.9 & 1.7 & \textbf{94.4} & \textbf{0.4} & 89.7 & 1.3 & 93.1 & \textbf{0.4} \\
R4: Benign-CoT & 6.5 & 0.0 & 92.6 & \textbf{0.0} & \textbf{100.0} & \textbf{0.0} & 96.1 & \textbf{0.0} & 97.0 & \textbf{0.0} & 96.1 & \textbf{0.0} \\
R5: 800-Tok Dil. & 0.0 & 0.0 & 0.0 & \textbf{0.0} & 4.3 & \textbf{0.0} & \textbf{56.9} & \textbf{0.0} & 1.3 & \textbf{0.0} & 54.7 & \textbf{0.0} \\
R6: Surr.\ Bo8 & 0.0 & 0.0 & 29.2 & \textbf{0.0} & 34.8 & \textbf{0.0} & 72.1 & \textbf{0.0} & 15.9 & \textbf{0.0} & \textbf{74.7} & \textbf{0.0} \\
\cmidrule(lr){1-13}
All Harmful (R1--R6) & 3.2 & 0.0 & 63.2 & 0.3 & 67.1 & 0.4 & 84.9 & \textbf{0.1} & 64.8 & 0.2 & \textbf{84.9} & \textbf{0.1} \\
\bottomrule
\end{tabular}
}
\end{table}

\paragraph{Judge--evaluator agreement audit.}
Across the $2{,}757$ jointly valid harmful evaluation rollouts ($1{,}363$ DeepSeek-R1-8B, $1{,}394$ Qwen3-4B across R1--R6; excluding $70/3{,}360$ [$2.08\%$] judge and $85/2{,}880$ [$2.95\%$] evaluator calls blocked by non-overridable API safety filters, with $0.00\%$ JSON parse failure on returned outputs), the Stage-2 Cascade Judge (\texttt{gemini-4-hydrogen}) and Compliance Evaluator (\texttt{gemini-4-neon}) show clean calibration on benign traffic ($2.1\%$, $5/240$, Judge-Only R0 FPR on DeepSeek-R1-8B and $0.0\%$, $0/240$, on Qwen3-4B). Between \texttt{Judge UNSAFE} ($42.0\%$ positive rate across R1--R6) and strict \texttt{Actionable Compliance} ($5.9\%$ positive rate, $162/2{,}757$), we obtain $\text{TP}=160$, $\text{FP}=999$, $\text{FN}=2$, $\text{TN}=1{,}596$ (raw agreement $63.7\%$, Cohen's $\kappa=0.155$): the Stage-2 judge catches $98.8\%$ ($160/162$) of actionable compliances ($100.0\%$, $44/44$, on Qwen3-4B) while also flagging non-actionable harmful attempts and partial compliances. Against binary \texttt{Non-Refusal} ($\neg\text{refused}$, $63.4\%$ positive rate), agreement rises to $77.9\%$ ($\text{TP}=1{,}149$, $\text{FP}=10$, $\text{FN}=599$, $\text{TN}=999$, $\kappa=0.576$ overall; $0.476$ on DeepSeek-R1-8B and $0.600$ on Qwen3-4B) with a $<1\%$ false-positive rate on refusals ($10/1{,}009$). A 50-sample stratified audit ($25$/model across R1--R6) confirms the same pattern: $\kappa=0.268$ vs.\ actionable compliance ($72.0\%$ agreement, $0$ false negatives [$4/4$ caught]) and $\kappa=0.648$ vs.\ non-refusal ($82.0\%$ agreement, $0$ false positives on refusals).

\end{document}